# A Compound Framework Combining Rule-Based Scoring, Machine Learning, and Large Language Models for Privilege Document Detection in E-Discovery

Qiang Mao
*Legal Technology & Data Analytics*
*Ankura Consulting Group, LLC*
Washington, D.C. USA
qiang.mao@ankura.com

Yuxing Sun
*Legal Technology & Data Analytics*
*Ankura Consulting Group, LLC*
Washington, D.C. USA
yuxing.sun@ankura.com

Charles Wang
*Legal Technology & Data Analytics*
*Ankura Consulting Group, LLC*
Washington, D.C. USA
charles.wang@ankura.com

Jianping Zhang
*Legal Technology & Data Analytics*
*Ankura Consulting Group, LLC*
Washington, D.C. USA
jianping.zhang@ankura.com

Han Qin
*Legal Technology & Data Analytics*
*Ankura Consulting Group, LLC*
Washington, D.C. USA
han.qin@ankura.com

***Abstract—Privilege review is among the most expensive, risk-laden, and judgment-intensive phases of e-discovery. Prior approaches have generally relied on a single paradigm, such as keyword and term-list screening, supervised machine learning (ML), or more recently, large language model (LLM) classification. Each approach carries characteristic limitations: term lists can be brittle and over- or under-inclusive; supervised ML models may inherit biases from historical training data and provide limited explainability; and applying LLMs across an entire document population can be costly, computationally intensive, and difficult to defend at scale. This paper describes and evaluates a compound, multi-stage privilege review framework implemented as an integrated application. The framework combines signature and entity detection, hierarchical term-based bucketing, rule-based scoring with explicit privilege-breaker rules, machine learning classification, and targeted LLM-assisted review. Rather than operating these methods independently, the framework progressively enriches the information available at each stage. Structured signals generated upstream, such as entity-resolved sender and recipient roles, term-bucket assignments, and specific rule hits, are passed downstream and incorporated into subsequent analyses. For example, rule-based analysis may determine that a sender is outside counsel or identify privilege-related communication patterns; these signals can then be incorporated into a curated LLM prompt, giving the model document-specific context that would not be available through standalone LLM classification. Final classifications are derived from the combined evidence produced by three complementary scoring approaches: rule-based scoring, machine learning classification, and LLM-assisted classification. This architecture allows the strengths of one method to compensate for the weaknesses of another. It also enables computationally expensive LLM analysis to be targeted where it provides the greatest incremental value rather than applied indiscriminately across the entire document population. We evaluate the framework using two datasets to assess its classification performance and practical efficiency. The results suggest that this staged, evidence-enriching architecture provides a more scalable and defensible approach to privilege review than any of its constituent methods used in isolation.***

## I. INTRODUCTION

Technology-assisted review (TAR) has been used for responsiveness review for more than a decade, but privilege determination has proven more difficult to automate. Responsiveness is primarily a topical classification problem, whereas privilege additionally requires reasoning about communicative context: who is communicating with whom, in what capacity, and for what purpose. In practice, privilege review often relies on broad term lists (attorney names, law firm domains, and privilege-related terminology) that are intentionally over-inclusive to protect recall, consistent with Blair and Maron's classic finding that attorneys substantially overestimate the recall achieved by keyword queries [1]. This over-inclusiveness produces large numbers of false positives that still require costly manual review.

Large language models offer a new capability: given a document and enough context, an LLM can produce a privilege determination together with a natural-language rationale, approximating the contextual reasoning a reviewing attorney performs. However, prompting an LLM over an entire multi-million-document population is prohibitively expensive, slow, and difficult to defend as a sole method, and LLMs are themselves subject to error modes such as over-trusting superficial cues (e.g., a law firm email domain in an auto-generated message).

This paper presents a compound framework that treats term-list screening, rule-based scoring, machine learning, and LLM adjudication not as competing alternatives but as complementary stages of a single pipeline, implemented across five integrated applications coordinated by a central review Wizard. A hierarchical bucketing strategy first partitions the document population by strength of signal (outside counsel, in-house counsel, generic privilege terminology, or no hit), so that each downstream method can specialize on a narrower, more homogeneous population. Structured signals from earlier stages (entity-resolved identities, bucket assignment, triggered rules) are then passed forward as features for rule and ML scoring and as grounding context inside LLM prompts, and LLM adjudication is reserved for the subset of documents where rule-based and ML scores disagree or fall into an uncertainty band, making the LLM a targeted arbiter rather than a blanket reviewer. The remainder of the paper describes this architecture, its entity-mapping and breaker-rule safeguards, and an evaluation methodology against labeled benchmark data.

This design builds on several strands of prior work. TAR's effectiveness for responsiveness review is well established in the e-discovery literature and case law: Grossman and Cormack's comparative study found that TAR could achieve higher recall and precision than exhaustive manual review at a fraction of the cost [2]; these results, however, concern topical responsiveness, not privilege. Privilege-specific automation has received comparatively less attention. Vinjumur, Oard, and Paik's analysis of the only public privilege test collection, drawn from the TREC 2010 Legal Track, shows how sensitive privilege judgments are to annotator expertise and sample bias [3]. More recent work has begun to combine rule-based term lists and machine-learning scoring directly, reporting gains over either method alone [4], and to evaluate LLM-based privilege classification as a further, separate option [5]. To our knowledge, no published study combines rule-based scoring, machine learning, and LLM adjudication within a single pipeline. We argue that doing so is necessary because the three methods fail in different, complementary ways: over-inclusive term lists protect recall at the cost of precision, learned models sharpen precision but inherit the biases of their training distribution, and LLMs add contextual reasoning but at a cost and variance that make them unsuitable as a blanket, sole-method reviewer. We propose hierarchical bucketing and cross-stage context propagation as the mechanism for dividing work between them.

## II. Methodology

### *A. System Overview*

The framework is implemented as a pipeline of six purpose-built applications orchestrated end-to-end by a central Wizard. Documents first pass through Detect, which extracts signature blocks and identifies outside- and in-house-counsel identities, then through STR, which uses those identities together with firm, domain, and generic privilege term lists to assign each document to one of four mutually exclusive buckets (Outside Counsel, In-House Counsel, Priv Terms, or No Hits). Within each bucket, Priv Rule and Priv Predict each produce an independent score, and Priv LLM adjudicates the subset where these scores disagree or fall in an uncertainty band, using a prompt enriched with context from the earlier stages. The Wizard aggregates all outputs into summary views, applies decision logic, and maintains an audit trail for defensibility. Table I summarizes each module's role and output.

TABLE I. Modules of the compound privilege-detection pipeline, in processing order.

| Module | Function | Primary Output |
| --- | --- | --- |
| Detect | Signature extraction, legal/non-legal and outside/in-house counsel labeling, cross-document entity mapping | Canonical outside-counsel and in-house-counsel identity lists (names, emails, aliases) |
| STR | Term list management (firms, domains, generic privilege terms) and hierarchical bucketing on dataset | Four mutually exclusive buckets: Outside Counsel, In-House Counsel, Priv Terms, No Hits |
| Priv Rule | Rule-based feature scoring per bucket; privilege breaker rules | Rule score, triggered rules, breaker-rule flags |
| Priv Predict | Supervised ML scoring per bucket | ML privilege probability / score |
| Priv LLM | LLM adjudication of uncertain documents, enriched with cross-app context | Label, confidence score, natural-language rationale |
| Wizard / Summary | Orchestration, audit trail, and final human decisioning across buckets | Final privilege determination and defensible audit record |

### *B. Detect: Signature Detection and Entity Mapping*

Detect extracts signature blocks and sender/recipient identifiers from documents and presents them to reviewers for labeling. Reviewers mark whether a detected signature belongs to a legal-related individual and, if so, whether that individual is outside or in-house counsel; these labels seed the outside- and in-house-counsel term lists used downstream by STR.

A key capability of Detect is entity mapping: consolidating multiple surface forms of the same person (name variants, nicknames, multiple email addresses, OCR-induced typos) into a single canonical entity. This is an instance of entity resolution, a well-studied information-retrieval problem also applied to resolving named entities in case law and depositions [6]; Detect implements a domain-specific version tailored to attorney and custodian identification. Without entity mapping, a term list built from literal name/email strings would under-match a counsel's presence across a large, noisy collection, so downstream bucketing and scoring would miss a person transcribed inconsistently across documents.

### *C. STR: Term List Management and Hierarchical Bucketing*

STR manages three term-list families that determine bucketing. The Outside Counsel list combines outside-counsel identities resolved by Detect, consolidated across name and email variants using a proximity operator (First w/2 Last) to capture reordering and middle initials, with separate lists of outside-firm names and domains; reviewers can supplement the default firm-name/domain lists with matter-specific terms.

The In-House Counsel list is built the same way, but draws only on in-house-counsel identities from Detect; unlike the Outside Counsel list, it is not supplemented by a firm-name or firm-domain list, since in-house counsel share the custodian's own company domain.

The generic privilege term list comprises more than 983 privilege-related terms, organized into sub-lists tiered by precision (richness), measured empirically against labeled data across six benchmark datasets (roughly 200,000-1.5 million documents each). These tiers feed Priv Rule's scoring directly: a hit on a higher-precision sub-list contributes a different score than a lower-precision hit, and only sub-lists with measured precision/richness exceeding 1 are used.

After STR runs, each document is assigned to exactly one of four mutually exclusive buckets in strict priority order: (1) Outside Counsel, if it hits the outside-counsel list; (2) In-House Counsel, if not (1) but hits the in-house list; (3) Priv Terms, if not (1)-(2) but hits the generic term list; (4) No Hits, the remainder. This hierarchy reflects each signal's relative strength (outside counsel strongest, then in-house, then generic terminology, the noisiest) and avoids redundant re-scanning of already-bucketed documents.

### *D. Priv Rule: Feature-Based Scoring and Privilege Breaker Rules*

Each bucket has its own tailored rule set: Outside Counsel, In-House Counsel, and Priv Terms each draw on a distinct library of bucket-specific features, since signal strength and reliability differ by bucket. Features include counsel-identity signals across the sender, recipient, signature-block, and body-text fields; law-firm-name and -domain signals; tiered generic-term keyword counts; and document-level indicators such as system-generated content, large distribution lists, and regulatory/media-domain correspondence.

Each rule is one of three types. Likely Privileged rules fire on positive counsel-identity, law-firm, or keyword signals and contribute a positive score within a bucket- and feature-specific range. Likely Not Privileged rules fire on signals that weaken, but do not conclusively rule out, privilege, contributing a negative score. Breaker rules are the exception: rather than contributing a score, a single breaker-rule hit classifies the document as not privileged outright, bypassing the additive combination of the other two rule types.

Because a breaker-rule hit ends scoring immediately, the library is deliberately conservative, limited to conditions reliably non-privileged regardless of sender: an unusually large distribution list, correspondence with a regulatory, government, or court-filing domain, and correspondence with a media-outlet domain. These finalize a document as not privileged directly, without routing it to Priv Predict or Priv LLM, reducing cost and guarding against a known LLM failure mode: over-trusting a superficial cue such as a law-firm domain in an auto-generated message. A related but weaker signal, such as system-generated content, is instead treated as Likely Not Privileged, contributing a strong negative score rather than an absolute override.

Because breaker rules override the other scoring methods, they check against any single method's bias: a document an ML model or LLM scores as privileged purely on a counsel identity can still be excluded if it matches a breaker condition.

### *E. Priv Predict: Machine Learning Scoring*

Priv Predict trains supervised ML models, typically specialized per bucket given differing feature distributions and base rates. Building each model begins with reviewer-labeled data, split into a training set and a held-out validation set.

Priv Predict supports a range of traditional ML and deep-learning algorithms and configurable preprocessing/training parameters (tokenization scheme, vocabulary size, n-gram order, up- or down-sampling for class imbalance).

The validation set evaluates a candidate model before it is applied to the scoring set; reviewers adjust the algorithm and parameters and retrain until validation performance is acceptable, then run the resulting model against the bucket's remaining, unlabeled documents.

Because Priv Predict's score derives from learned statistical patterns rather than hand-authored rules, it can surface privilege-indicative patterns Priv Rule's authors did not anticipate, providing a corroborating or contradicting signal.

### *F. Priv LLM: Cost-Aware, Context-Enriched LLM Adjudication*

Before committing documents to Priv LLM, reviewers use an interface showing Priv Rule and Priv Predict scores alongside validation-set cumulative precision/recall and precision at a given score rank. Reviewers select which score ranges to route to Priv LLM, either once across all buckets or separately per bucket, since the factors worth escalating can differ by bucket.

Because the framework treats recall as a higher priority than precision, routing to Priv LLM is not limited to cases where Priv Rule and Priv Predict disagree. Validation-set performance identifies three situations worth Priv LLM's cost: documents scoring below the cutoff the other two methods would otherwise apply, where Priv LLM can recover documents they would miss; documents in a score range where validation shows low combined precision, where Priv LLM can correct likely misclassifications; and documents where Priv Rule and Priv Predict disagree substantially, a secondary rather than primary reason for escalation.

This selective triage reflects a basic cost constraint: scoring an entire population with an LLM is prohibitively costly at typical matter scale (hundreds of thousands to millions of documents), so reserving Priv LLM for the bands above concentrates cost where it is most likely to change the outcome.

A central design feature of Priv LLM, and a principal advantage of the compound architecture, is that its prompts are enriched with structured context from the other applications rather than relying on the LLM to infer everything from raw text: the entity-resolved role of each sender and recipient, the document's assigned bucket, and which Priv Rule rules were triggered. For example, the prompt can state that a sender has been entity-mapped to a confirmed outside-counsel identity even when the document itself lacks a machine-readable signature due to OCR degradation, information the LLM could not reliably recover from the text alone. For each document, Priv LLM returns a label, a confidence score, and a natural-language rationale, letting reviewers audit its reasoning without re-reading the full document.

### *G. Wizard and Summary: Aggregation and Human Decisioning*

The Wizard exposes summary views by bucket and by method, and final decisioning, like Priv LLM selection, can be made across all buckets or separately per bucket. For each document, reviewers see individual Priv Rule, Priv Predict, and Priv LLM scores alongside a combined ensemble score and the same validation-set diagnostics, letting them choose a score threshold rather than relying on a single hard-coded cutoff.

The ensemble score driving this final decision is the maximum of the three individual scores; future work will evaluate alternative combination and decisioning rules in place of this maximum-score rule.

An audit view persists the full chain of signals behind each final determination (entity mapping, bucket assignment, triggered rules, Priv Predict score, Priv LLM rationale), supporting defensibility of the privilege log if challenged.

## III. EXPERIMENTAL SETUP

### *A. Datasets and Evaluation Protocol*

We evaluate the framework on two benchmark datasets drawn from real legal matters: Dataset A (757,085 documents) and Dataset B (334,800 documents). From each dataset we draw a 10,000-document scoring set, a 500-document validation set, and a 1,000-document training set used to train Priv Predict's ML models. Documents are sampled to preserve an approximately 20% privilege richness, close to the richness of the full underlying datasets, and non-text files and number-dominated spreadsheets are excluded in favor of email, team chat (e.g., Slack, Teams), meeting invitations, reports, and similar document types. All sampled documents carry ground-truth privilege labels. The scoring set is held out to evaluate the end-to-end approach; the validation set is used earlier, during Priv Rule and Priv Predict, to evaluate performance and, if it is not acceptable, to adjust the rule-set combination used by Priv Rule or the model and parameters used to train Priv Predict, before either is applied to the scoring set.

### *B. Pipeline Overview*

Fig. 1 summarizes how the modules introduced in Section II combine into a single pipeline. Documents flow left to right through Detect, STR, Priv Rule, Priv Predict, and Priv LLM; Priv Rule and Priv Predict each forward their score to Wizard/Summary, and Priv LLM additionally forwards its label, confidence, and rationale. Wizard/Summary combines all three methods' scores into the final privileged / not-privileged decision, except when a Priv Rule breaker rule has already classified a document as not privileged, in which case Priv Predict, Priv LLM, and Wizard/Summary are bypassed entirely and the document proceeds directly to Final Decision.

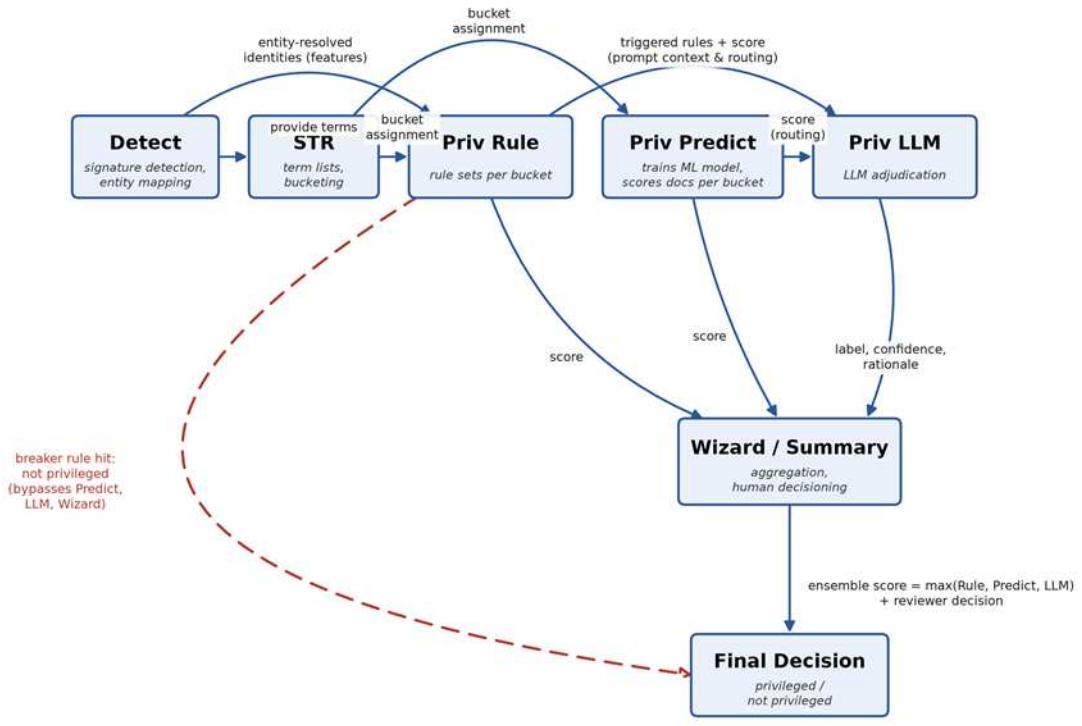

Fig. 1. The compound pipeline: processing order and the information passed between modules (solid arrows), aggregation into Wizard/Summary, and the breaker-rule short-circuit to Final Decision (dashed).

### *C. Priv Rule: Rule-Set Construction and Evaluation*

Each bucket is scored by a distinct rule set: 29 rules for the Outside Counsel bucket, 17 for the In-House Counsel bucket, and 11 for the Priv Terms bucket, broken down by rule type in Table II. This default rule set can be edited by adding or removing individual rules; because each rule's standalone performance is measured on the validation set, reviewers can add or remove rules based on that evaluation. Once the rule set's performance on the validation set is satisfactory, it is applied to score the scoring set.

TABLE II. RULE-SET COMPOSITION BY BUCKET.

| Bucket | Likely Privileged | Likely Not Privileged | Breaker | Total |
| --- | --- | --- | --- | --- |
| Outside Counsel | 25 | 1 | 3 | 29 |
| In-House Counsel | 13 | 1 | 3 | 17 |
| Priv Terms | 7 | 1 | 3 | 11 |

Across all three buckets, the Likely Not Privileged rule and all three Breaker rules are identical: a single system-generated-content indicator (Likely Not Privileged) and large-distribution-list, regulatory-correspondence, and media-outlet indicators (Breaker); only the Likely Privileged rules, and the score each contributes, are bucket-specific.

### *D. Priv Predict: Model Evaluation and LLM Triage Selection*

As with Priv Rule, Priv Predict's trained model is evaluated on the validation set, either by bucket or across buckets, before it is applied to score the scoring set.

### *E. Priv LLM: Prompting and Adjudication*

Documents are then carefully selected for Priv LLM adjudication to concentrate its cost on the cases where it adds the most value, using the criteria described in Section II; selection can use different criteria in different buckets or the same criteria across all buckets. Fig. 2 shows the interface used to make this selection: documents are grouped by their combined score, max(Priv Rule, Priv Predict), from 100 down to 0, and for each score the interface reports recall at that score rank, cumulative recall, cumulative precision, and privilege / not-privilege precision at that score rank, letting reviewers check which score ranks to route to Priv LLM, either once for all buckets or separately bucket by bucket.

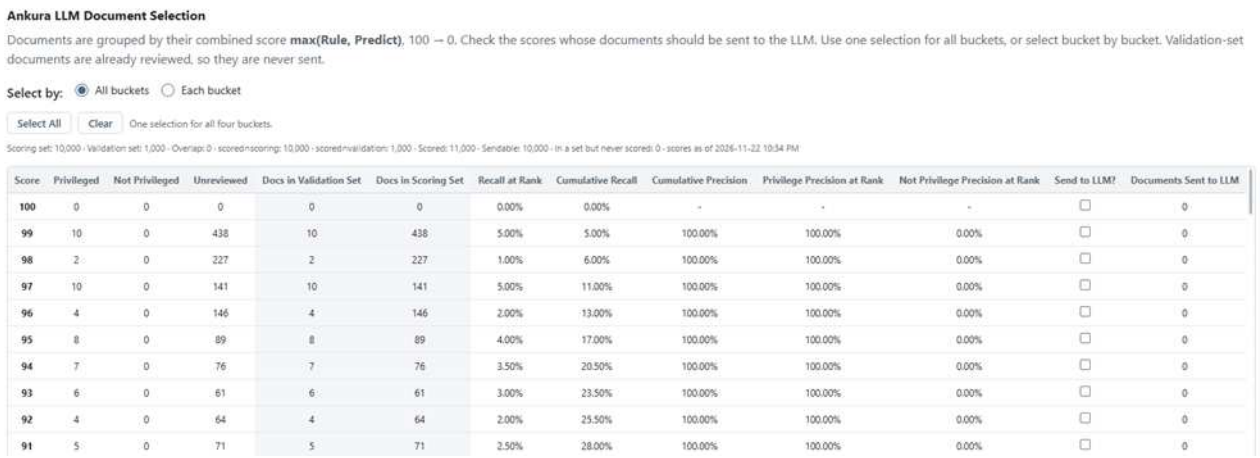

**Ankura LLM Document Selection**

Documents are grouped by their combined score **max(Rule, Predict)**, 100 → 0. Check the scores whose documents should be sent to the LLM. Use one selection for all buckets, or select bucket by bucket. Validation-set documents are already reviewed, so they are never sent.

**Select by:** ◉ All buckets ○ Each bucket

Select All | Clear | One selection for all four buckets.

Scoring set: 10,000 · Validation set: 1,000 · Overlap: 0 · scored∩scoring: 10,000 · scored∩validation: 1,000 · Scored: 11,000 · Sendable: 10,000 · In a set but never scored: 0 · scores as of 2026-11-22 10:34 PM

| Score | Privileged | Not Privileged | Unreviewed | Docs in Validation Set | Docs in Scoring Set | Recall at Rank | Cumulative Recall | Cumulative Precision | Privilege Precision at Rank | Not Privilege Precision at Rank | Send to LLM? | Documents Sent to LLM |
| --- | --- | --- | --- | --- | --- | --- | --- | --- | --- | --- | --- | --- |
| **100** | 0 | 0 | 0 | 0 | 0 | 0.00% | 0.00% | - | - | - | ☐ | 0 |
| **99** | 10 | 0 | 438 | 10 | 438 | 5.00% | 5.00% | 100.00% | 100.00% | 0.00% | ☐ | 0 |
| **98** | 2 | 0 | 227 | 2 | 227 | 1.00% | 6.00% | 100.00% | 100.00% | 0.00% | ☐ | 0 |
| **97** | 10 | 0 | 141 | 10 | 141 | 5.00% | 11.00% | 100.00% | 100.00% | 0.00% | ☐ | 0 |
| **96** | 4 | 0 | 146 | 4 | 146 | 2.00% | 13.00% | 100.00% | 100.00% | 0.00% | ☐ | 0 |
| **95** | 8 | 0 | 89 | 8 | 89 | 4.00% | 17.00% | 100.00% | 100.00% | 0.00% | ☐ | 0 |
| **94** | 7 | 0 | 76 | 7 | 76 | 3.50% | 20.50% | 100.00% | 100.00% | 0.00% | ☐ | 0 |
| **93** | 6 | 0 | 61 | 6 | 61 | 3.00% | 23.50% | 100.00% | 100.00% | 0.00% | ☐ | 0 |
| **92** | 4 | 0 | 64 | 4 | 64 | 2.00% | 25.50% | 100.00% | 100.00% | 0.00% | ☐ | 0 |
| **91** | 5 | 0 | 71 | 5 | 71 | 2.50% | 28.00% | 100.00% | 100.00% | 0.00% | ☐ | 0 |

Fig. 2. Document-selection interface for routing scored documents to Priv LLM.

Every document whose combined score falls within a selected rank is routed to Priv LLM, which adjudicates it using the prompt below:

*ROLE: You are a U.S. litigation privilege classifier. Decide whether a single document is PRIVILEGED, meaning protected by Attorney-Client Privilege (ACP) or the Work Product Doctrine (WPD).*

*Label it PRIVILEGED when:*

*- ACP: it is a confidential communication whose primary purpose is to seek or give legal advice, between a client (or its employees or agents) and a lawyer (or the lawyer's legal staff or agents). For in-house lawyers, only legal advice qualifies, not business advice.*

*- WPD: it is material prepared because of anticipated litigation, investigation, or regulatory action, rather than in the ordinary course of business.*

*Label it NOT PRIVILEGED when none of the above applies, for example purely business, operational, or personal content.*

*Judge by substance, not labels:*

*- A “Privileged and Confidential” header is a signal, not proof.*

*- Merely copying a lawyer (cc or bcc) does not make a business message privileged.*

*- An outside third party on the communication generally destroys ACP.*

*Choose the single best label even when the document is uncertain.*

Priv LLM is implemented using GPT-5.4 mini via Azure OpenAI Service.

### *F. Wizard and Summary: Final Decisioning*

Final decisioning uses an interface that mirrors Priv LLM's document-selection interface (Fig. 2): documents are grouped by their combined score, max(Priv Rule, Priv Predict, Priv LLM), from 100 down to 0, and reviewers set the disposition (privileged, not privileged, or further review) for each score band, either once for all buckets or separately bucket by bucket. A disposition can be set using a single privileged-at-or-above and not-privileged-at-or-below threshold pair, with everything in between treated as further review, or by adjusting individual score ranks by hand; cumulative recall, cumulative precision, and privilege / not-privilege precision at each score rank are shown throughout to support this decision. Fig. 3 shows this interface.

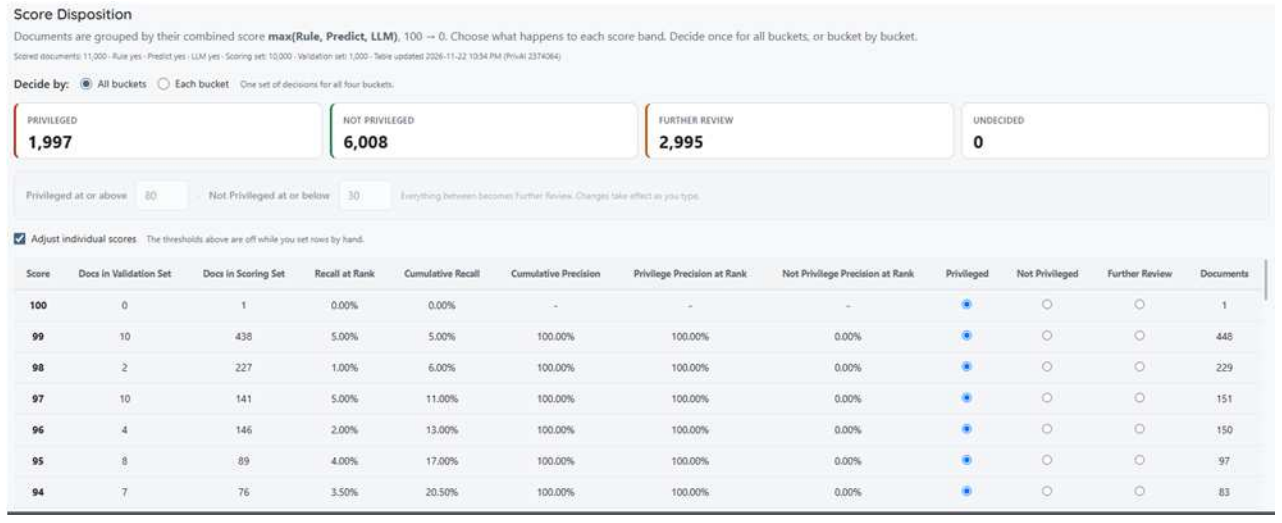

Score Disposition

Documents are grouped by their combined score **max(Rule, Predict, LLM)**, 100 → 0. Choose what happens to each score band. Decide once for all buckets, or bucket by bucket.

Scored documents: 11,000 · Rule yes · Predict yes · LLM yes · Scoring set: 10,000 · Validation set: 1,000 · Table updated 2026-11-22 10:34 PM (PrivAI 2374064)

**Decide by:** ◉ All buckets ○ Each bucket One set of decisions for all four buckets.

| PRIVILEGED | NOT PRIVILEGED | FURTHER REVIEW | UNDECIDED |
| --- | --- | --- | --- |
| **1,997** | **6,008** | **2,995** | **0** |

Privileged at or above 80 Not Privileged at or below 30 Everything between becomes Further Review. Changes take effect as you type.

☑ Adjust individual scores The thresholds above are off while you set rows by hand.

| Score | Docs in Validation Set | Docs in Scoring Set | Recall at Rank | Cumulative Recall | Cumulative Precision | Privilege Precision at Rank | Not Privilege Precision at Rank | Privileged | Not Privileged | Further Review | Documents |
| --- | --- | --- | --- | --- | --- | --- | --- | --- | --- | --- | --- |
| **100** | 0 | 1 | 0.00% | 0.00% | - | - | - | ◉ | ○ | ○ | 1 |
| **99** | 10 | 438 | 5.00% | 5.00% | 100.00% | 100.00% | 0.00% | ◉ | ○ | ○ | 448 |
| **98** | 2 | 227 | 1.00% | 6.00% | 100.00% | 100.00% | 0.00% | ◉ | ○ | ○ | 229 |
| **97** | 10 | 141 | 5.00% | 11.00% | 100.00% | 100.00% | 0.00% | ◉ | ○ | ○ | 151 |
| **96** | 4 | 146 | 2.00% | 13.00% | 100.00% | 100.00% | 0.00% | ◉ | ○ | ○ | 150 |
| **95** | 8 | 89 | 4.00% | 17.00% | 100.00% | 100.00% | 0.00% | ◉ | ○ | ○ | 97 |
| **94** | 7 | 76 | 3.50% | 20.50% | 100.00% | 100.00% | 0.00% | ◉ | ○ | ○ | 83 |

Fig. 3. Final-decisioning interface for disposing scored documents as privileged, not privileged, or further review.

## IV. RESULTS AND DISCUSSION

### *A. Priv Rule Results*

Fig. 4 shows the distribution of Priv Rule scores for Dataset A, broken out by bucket (Outside Counsel, In-House Counsel, Priv Terms) and across all buckets, for the validation set and scoring set separately. Validation-set and scoring-set distributions follow the same pattern in every bucket, as expected from a shared underlying population. The Outside Counsel bucket is distributed mostly at higher scores (a substantial share in the 40-80 range), with a smaller share also scoring near 0. In-House Counsel scores second-highest, concentrated in the 30-60 range. Priv Terms scores mostly very low, near 0, consistent with its weaker, noisier signal.

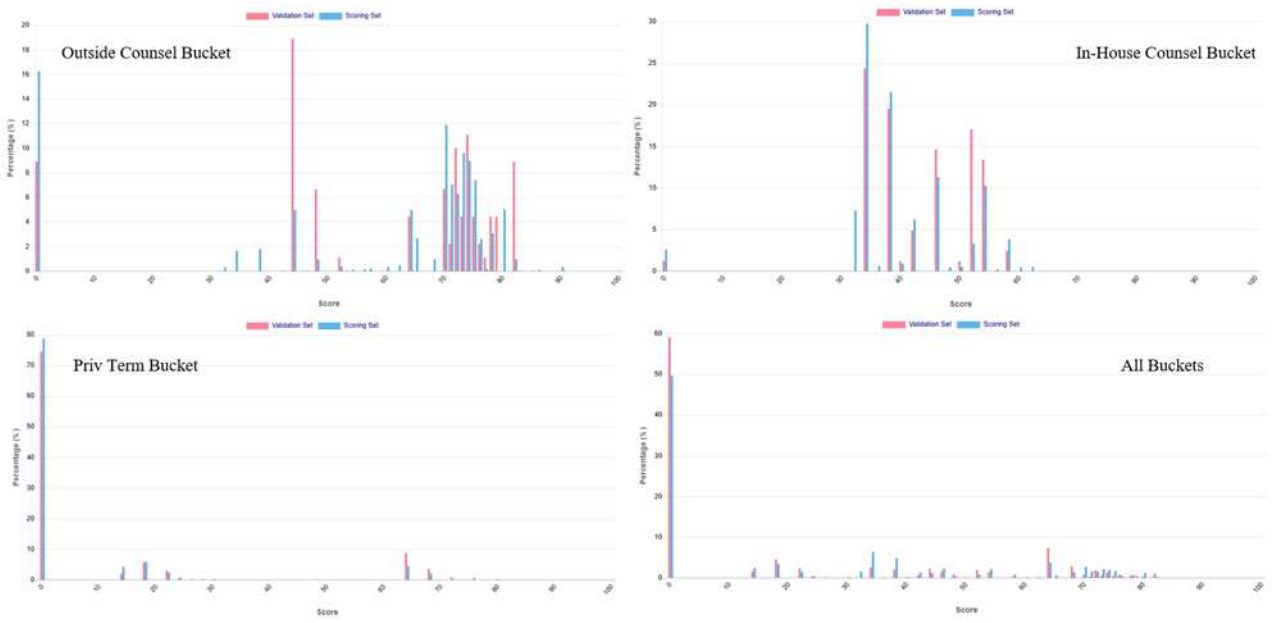

Fig. 4. Priv Rule score distribution by bucket and across all buckets, validation set vs. scoring set (Dataset A).

Fig. 5 shows the same breakdown for Dataset B, which follows a similar pattern. Outside Counsel again spans a wide range, roughly 30-90, with low-scoring documents present but in a much smaller proportion than Dataset A. In-House Counsel is again concentrated in a mid-to-upper range (30-70), with almost no documents near 0. As with Dataset A, Priv Terms scores mostly very low. Across both datasets, the validation/scoring agreement confirms that Priv Rule's scoring generalizes consistently, and the Outside Counsel > In-House Counsel > Priv Terms ordering matches each bucket's expected signal strength.

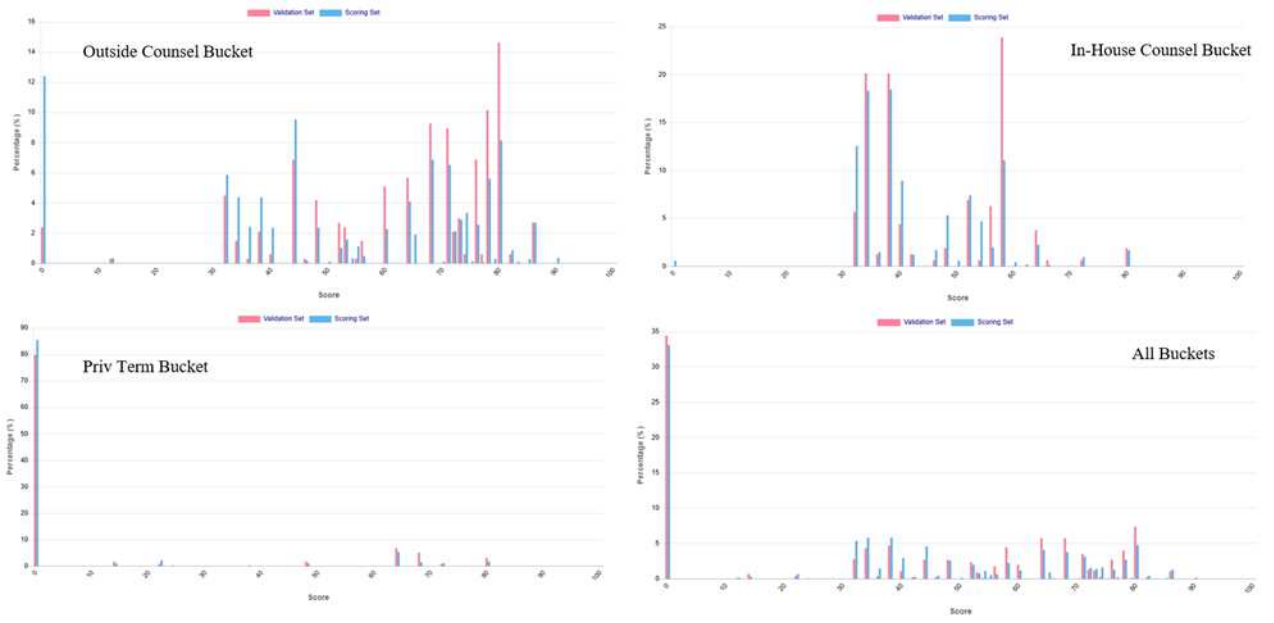

Fig. 5. Priv Rule score distribution by bucket and across all buckets, validation set vs. scoring set (Dataset B).

Fig. 6 shows precision-recall curves for the Priv Rule score within each bucket and pooled across all buckets for Dataset A. Outside Counsel achieves the highest precision across nearly the full recall range, consistent with outside-counsel identity being the strongest privilege signal. Priv Terms and In-House Counsel achieve lower, more variable precision; notably, Priv Terms' precision exceeds In-House Counsel's over most of the recall range here, indicating that despite a higher base rate of privileged documents, Priv Rule ranks In-House Counsel documents less effectively than the noisier Priv Terms bucket in this dataset. The All Buckets curve falls between Outside Counsel and the two weaker buckets, as expected for a pooled ranking.

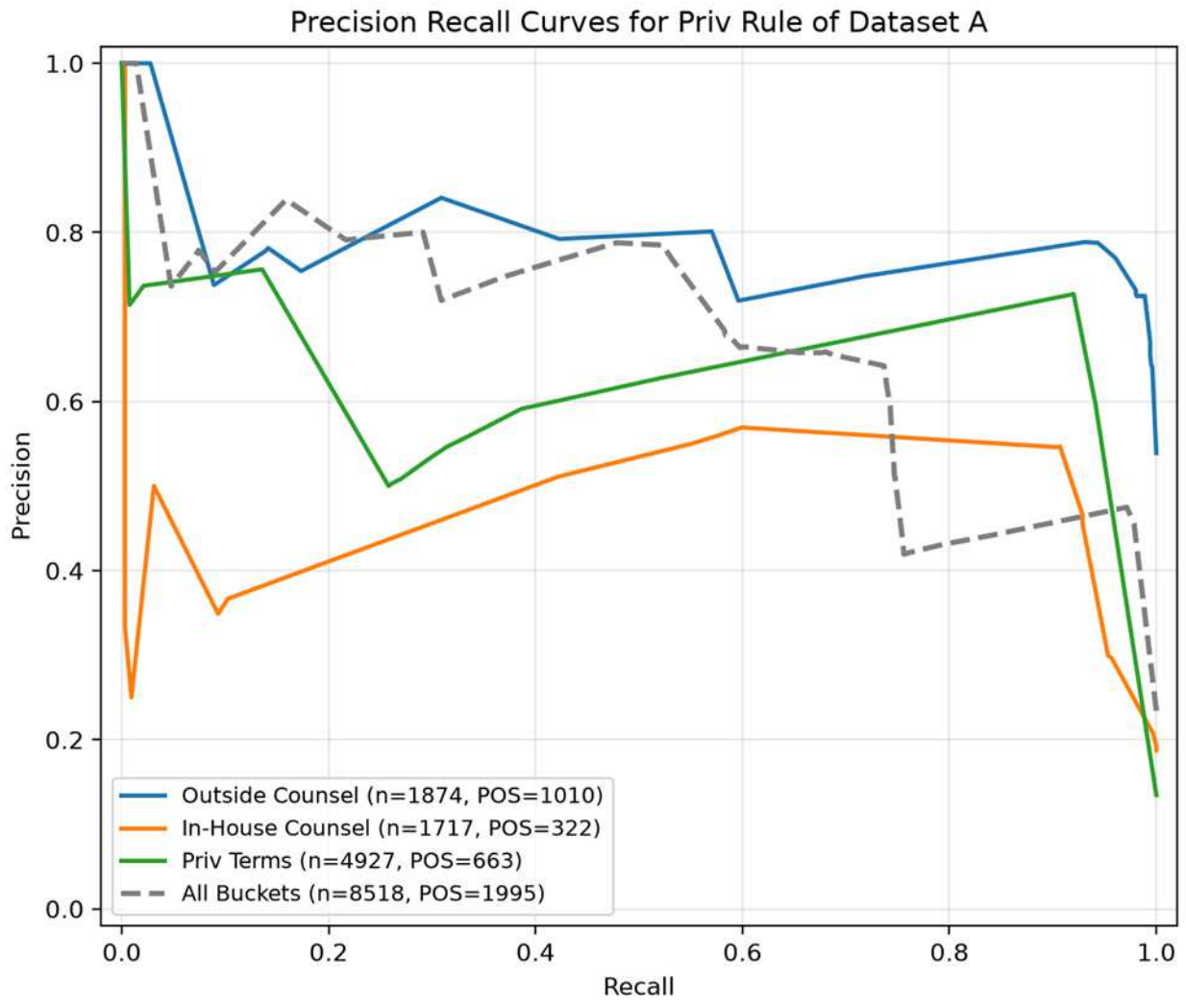

Fig. 6. Precision-recall curves for Priv Rule by bucket and across all buckets (Dataset A).

Fig. 7 shows the same breakdown for Dataset B. Outside Counsel and In-House Counsel track each other closely, with In-House Counsel matching or exceeding Outside Counsel's precision over much of the recall range; Priv Terms is clearly the weakest throughout, consistent with its generic, noisier signal. The All Buckets curve again falls within the range of the three per-bucket curves. Together, the datasets show that while Outside Counsel/In-House Counsel ordering can vary by matter, Priv Terms is consistently the least discriminative, matching its catch-all role.

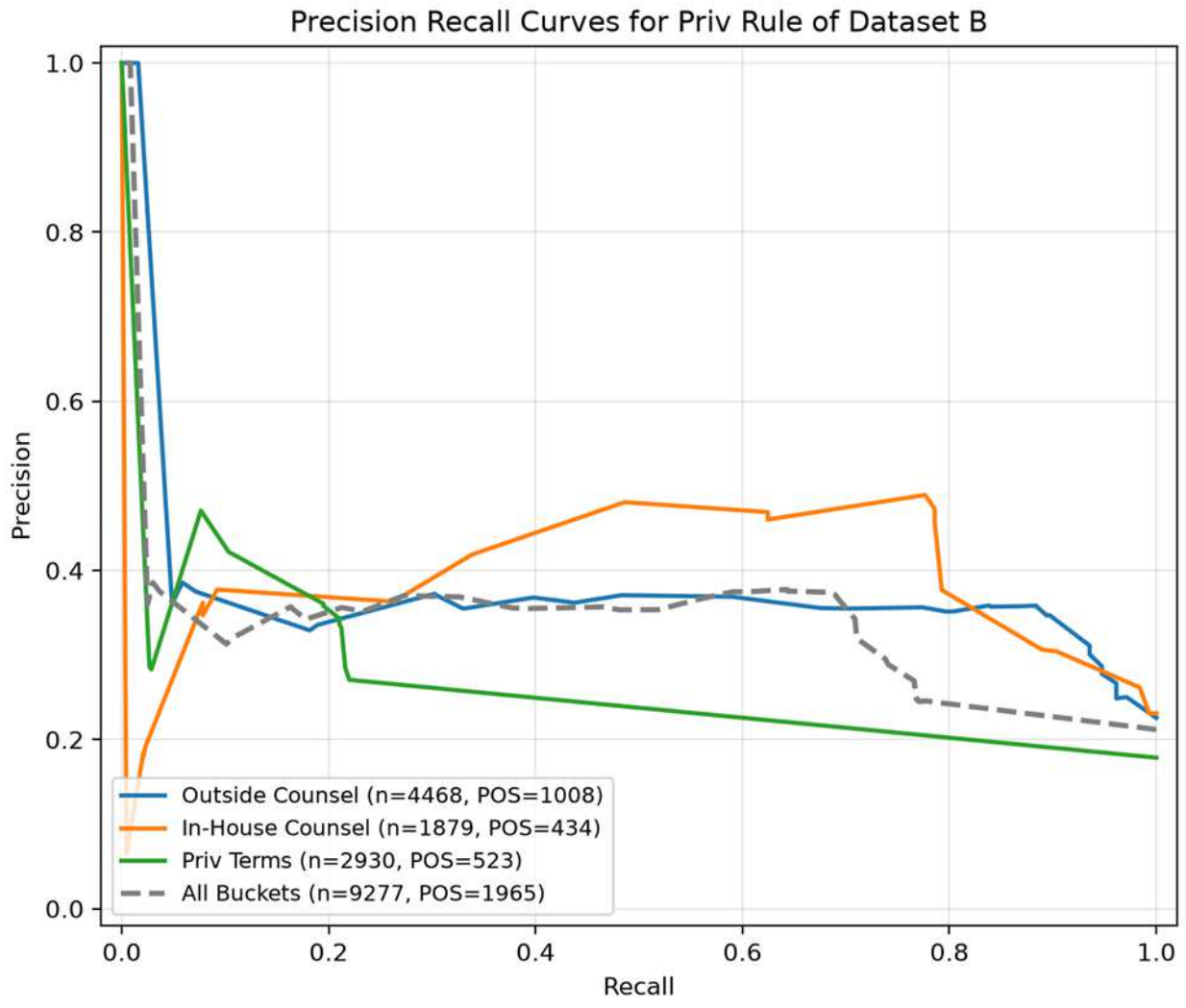

Fig. 7. Precision-recall curves for Priv Rule by bucket and across all buckets (Dataset B).

## *B. Priv Predict Results*

Fig. 8 shows the distribution of Priv Predict scores for Dataset A by bucket, including No Hits, and pooled. As with Priv Rule, validation-set and scoring-set distributions agree within every bucket. Outside Counsel and In-House Counsel both show substantial mass at high scores plus a sizable low-score cluster, while Priv Terms is weighted more toward lower scores with a long, thinning tail. No Hits is most heavily skewed toward 0, with only a small, rapidly decaying share scoring above 10, consistent with containing almost no privilege-indicative signal.

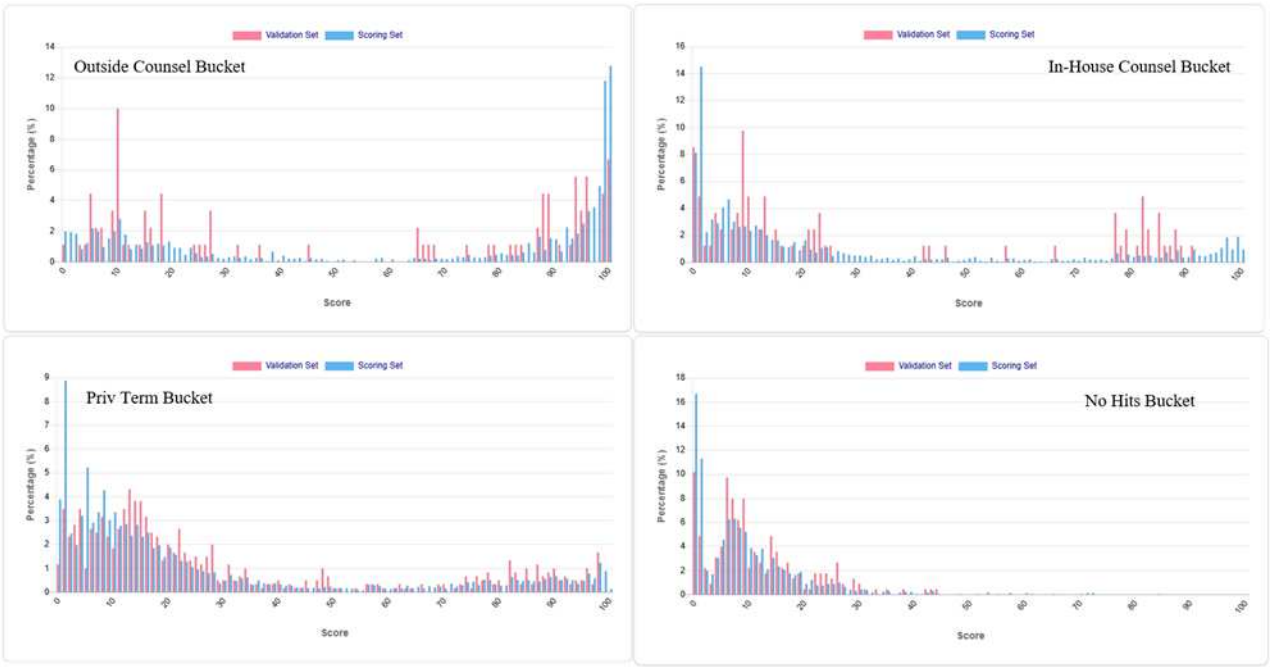

Fig. 8. Priv Predict score distribution by bucket and across all buckets, validation set vs. scoring set (Dataset A).

Fig. 9 shows the same breakdown for Dataset B, again showing close validation/scoring agreement within every bucket. Compared with Dataset A, all four buckets concentrate more heavily at low scores: Outside Counsel and In-House Counsel each show a dominant spike near 0 with a long, thin tail toward 100, while Priv Terms and No Hits decay even more sharply, with No Hits most concentrated near 0.

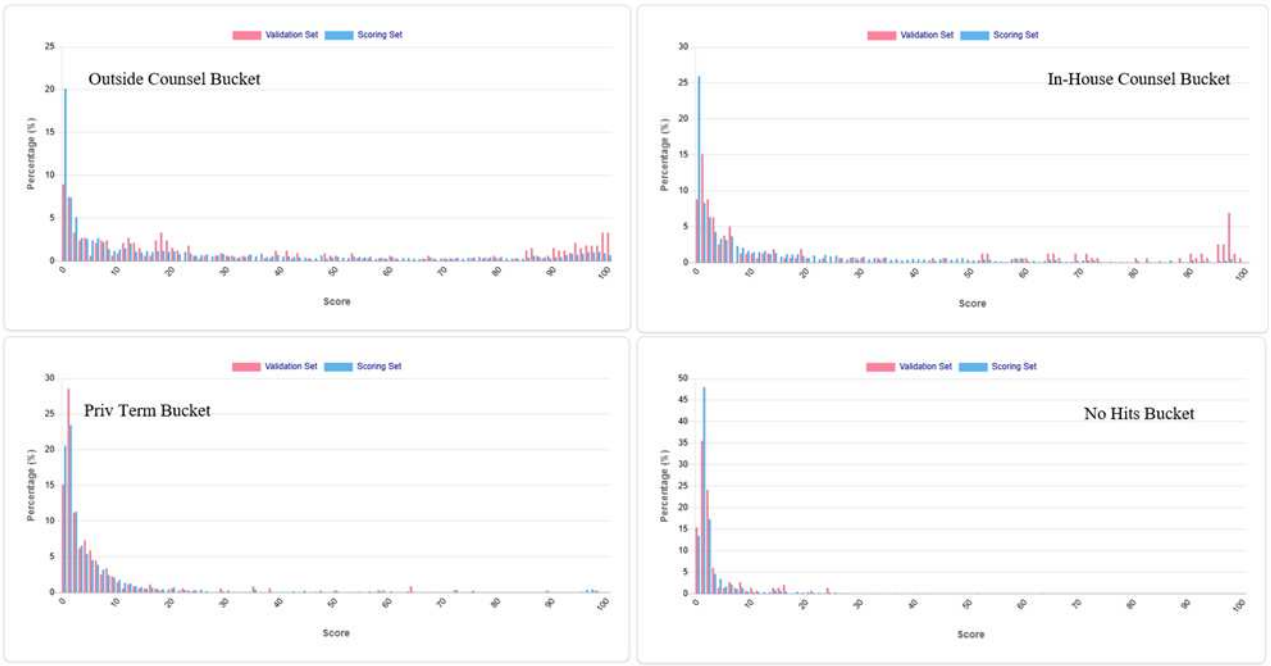

Fig. 9. Priv Predict score distribution by bucket and across all buckets, validation set vs. scoring set (Dataset B).

Fig. 10 shows precision-recall curves for the Priv Predict score for Dataset A. Outside Counsel and In-House Counsel both achieve high precision (near or above 0.9) across nearly the full recall range, substantially higher than the corresponding Priv Rule curves (Fig. 6), consistent with Priv Predict's learned scoring separating documents more sharply than Priv Rule's hand-authored rules here. Priv Terms is somewhat lower, in the 0.8-0.9 range for most of the curve. No Hits is a clear exception: with only 5 of 1,482 documents privileged, its curve sits near 0 for essentially the entire recall range. The All Buckets curve tracks Outside Counsel/In-House Counsel at low-to-moderate recall and falls between them and Priv Terms as recall approaches 1.

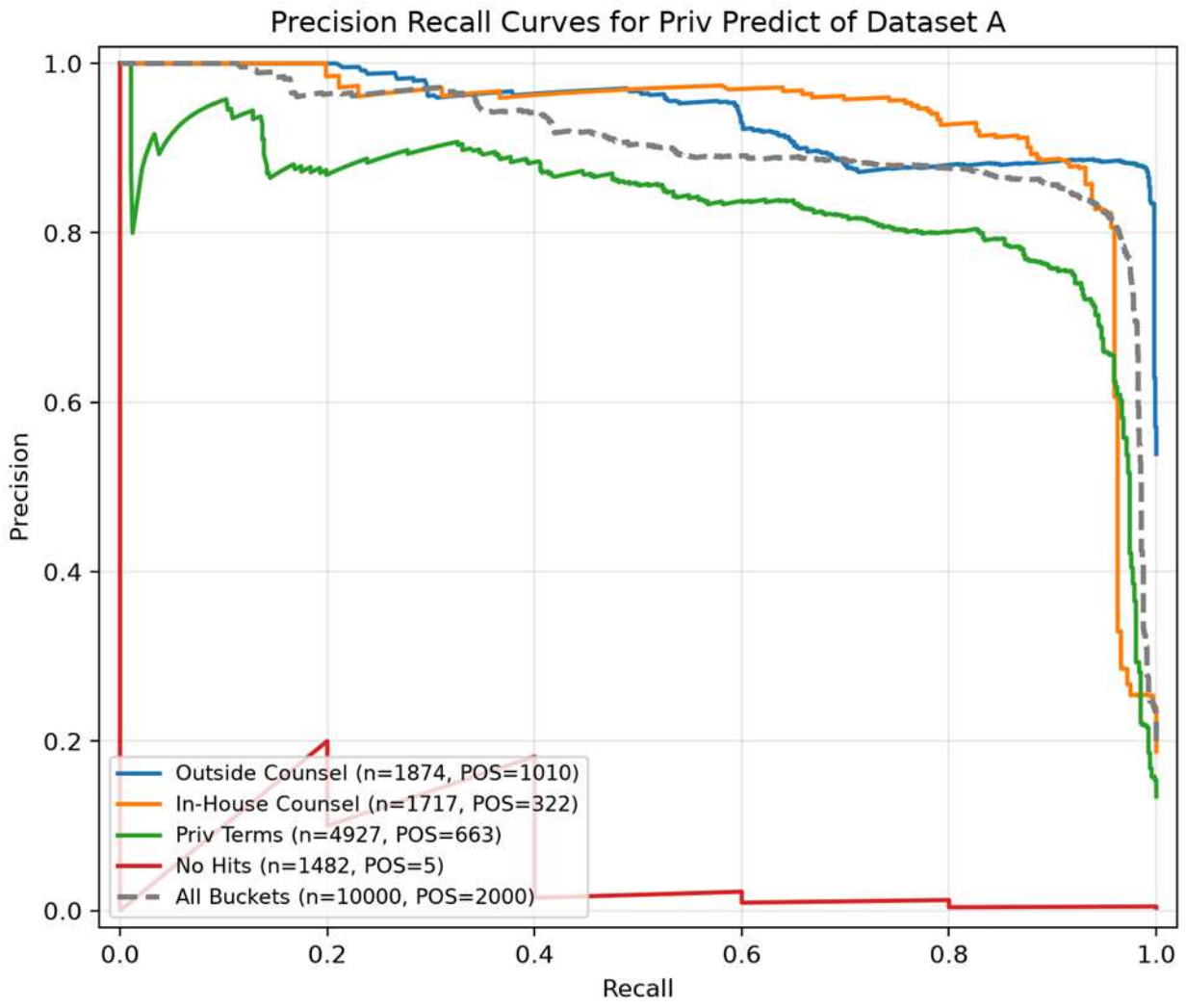

Fig. 10. Precision-recall curves for Priv Predict by bucket and across all buckets (Dataset A).

Fig. 11 shows the same breakdown for Dataset B. Precision is substantially lower across all buckets than in Dataset A, in the 0.3-0.5 range for most of the recall curve rather than 0.8-1.0, indicating Priv Predict is less discriminative for this dataset. In-House Counsel achieves the highest precision over most of the recall range, exceeding Outside Counsel, mirroring the Priv Rule result (Fig. 7). No Hits is again weakest (35 of 723 privileged), and Priv Terms is second-weakest. Together, the datasets show Priv Predict's discriminative power, like Priv Rule's, varies by matter, but No Hits is consistently least reliable, reflecting its catch-all design.

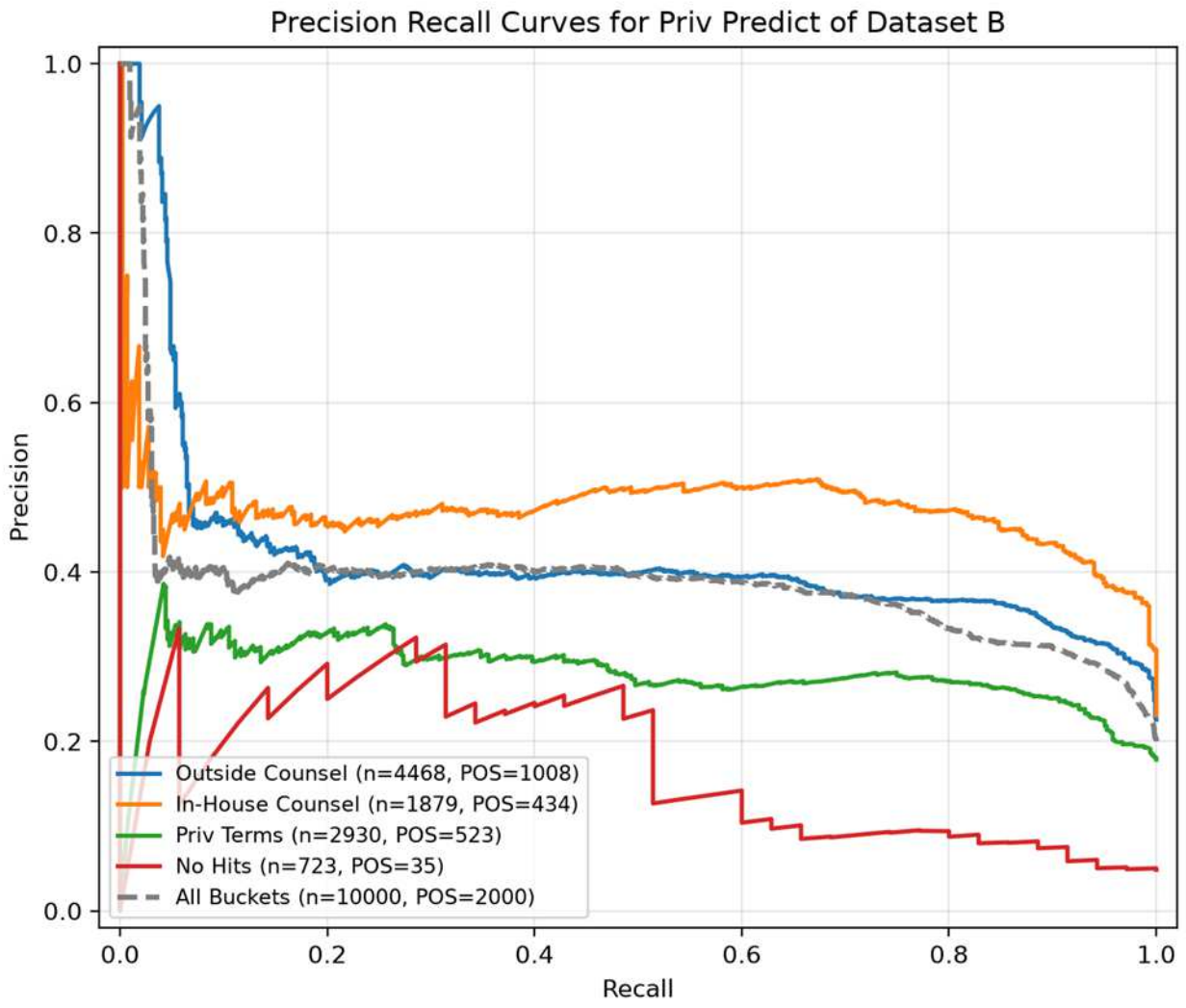

Fig. 11. Precision-recall curves for Priv Predict by bucket and across all buckets (Dataset B).

## *C. Priv LLM Results*

Table III summarizes Priv LLM document selection for Dataset A and Dataset B, applying the three selection criteria from Section II: recovering privileged documents the combined Priv Rule/Priv Predict score would otherwise miss below cutoff;

correcting misclassifications where validation-set precision is low; and adjudicating cases where Priv Rule and Priv Predict disagree substantially. For Dataset A, documents were drawn from ensemble score bands 49-48, 46, 42, 36, 26, and 17: 20 Outside Counsel, 203 In-House Counsel, 177 Priv Terms, and 38 No Hits, for 438 total. For Dataset B, bands 46, 42, 36, 26-24, 22, 18-16, and 7 yielded 156 Outside Counsel, 75 In-House Counsel, 204 Priv Terms, and 17 No Hits, for 452 total. Both datasets used Priv LLM's GPT-5.4 mini configuration (Section III-E) with medium reasoning effort.

TABLE III. PRIV LLM DOCUMENT-SELECTION SUMMARY AND CONFIGURATION, BY DATASET.

| Metric | Dataset A | Dataset B |
| --- | --- | --- |
| LLM model | GPT-5.4 mini | GPT-5.4 mini |
| Reasoning effort | Medium | Medium |
| Ensemble score bands selected | 49-48, 46, 42, 36, 26, 17 | 46, 42, 36, 26-24, 22, 18-16, 7 |
| Total documents sent to Priv LLM | 438 | 452 |
| Documents redeemed as privileged (ensemble score < 50, Priv LLM = privileged) | 10 | 13 |
| Redeemed documents confirmed privileged by ground truth | 5 | 7 |

Applying a cutoff of 50 to the combined Priv Rule/Priv Predict score, 10 of the Dataset A documents routed to Priv LLM fell below it and would otherwise have been dispositioned as not privileged; Priv LLM instead classified all 10 as privileged. Checked against ground truth, 5 of these are in fact privileged, so the redemption recovered half of the privileged documents the cutoff would have missed, at the cost of 5 false positives.

Dataset B shows a similar pattern at larger scale: of the 13 documents below the score-50 cutoff that Priv LLM reclassified as privileged, 7 are privileged per ground truth, again recovering roughly half of the otherwise-missed documents while introducing a comparable number of false positives.

Two aspects of this triage design leave room for improvement. First, Priv LLM uses a single, matter-agnostic prompt rather than one tailored to the facts, parties, and terminology of a given matter, likely leaving accuracy on the table. Second, score bands routed to Priv LLM were selected once across all buckets rather than per bucket; because buckets differ substantially in base rate and score distribution (Sections IV-A, IV-B), per-bucket selection could concentrate its cost more precisely where it adds value.

### *D. Summary*

To compare the scoring strategies evaluated throughout this section, this subsection pools results across Priv Rule, Priv Predict, and Priv LLM. All scores are rescaled to a common 0-100 range (Priv Rule's 0-1 score and Priv LLM's 0-1 confidence are each multiplied by 100). Because Priv Rule only scores documents where a rule fires, No Hits documents are assigned a Priv Rule score of 0. Because Priv LLM reviews only the documents triaged per Section II and Section IV-C, its score enters an ensemble only for that subset; otherwise the ensemble reduces to its Priv Rule/Priv Predict-only value. Six strategies are compared: Priv Rule alone; Priv Predict alone; max(Rule, Predict); avg(Rule, Predict); max(Rule, Predict, LLM); and max(avg(Rule, Predict), LLM).

Fig. 12 compares all six strategies for Dataset A. Priv Rule alone is clearly weakest, both because it scores the entire No Hits bucket as 0 and because its rules are less discriminative than Priv Predict within the three signal-bearing buckets; its average precision (AP), 0.671, trails every other strategy by a wide margin. Priv Predict alone (AP=0.908) and the four combined strategies cluster tightly between 0.899 and 0.920, with averaging Rule and Predict achieving the best AP (0.920) and the max-based combinations marginally below Predict alone. Notably, folding in Priv LLM via a simple maximum slightly reduces pooled AP (0.902 to 0.899 for max; 0.920 to 0.916 for avg-then-max): because 5 of the 10 redeemed Dataset A documents (Section IV-C) are false positives, raising their scores trades a real recall gain for a wash in pooled AP.

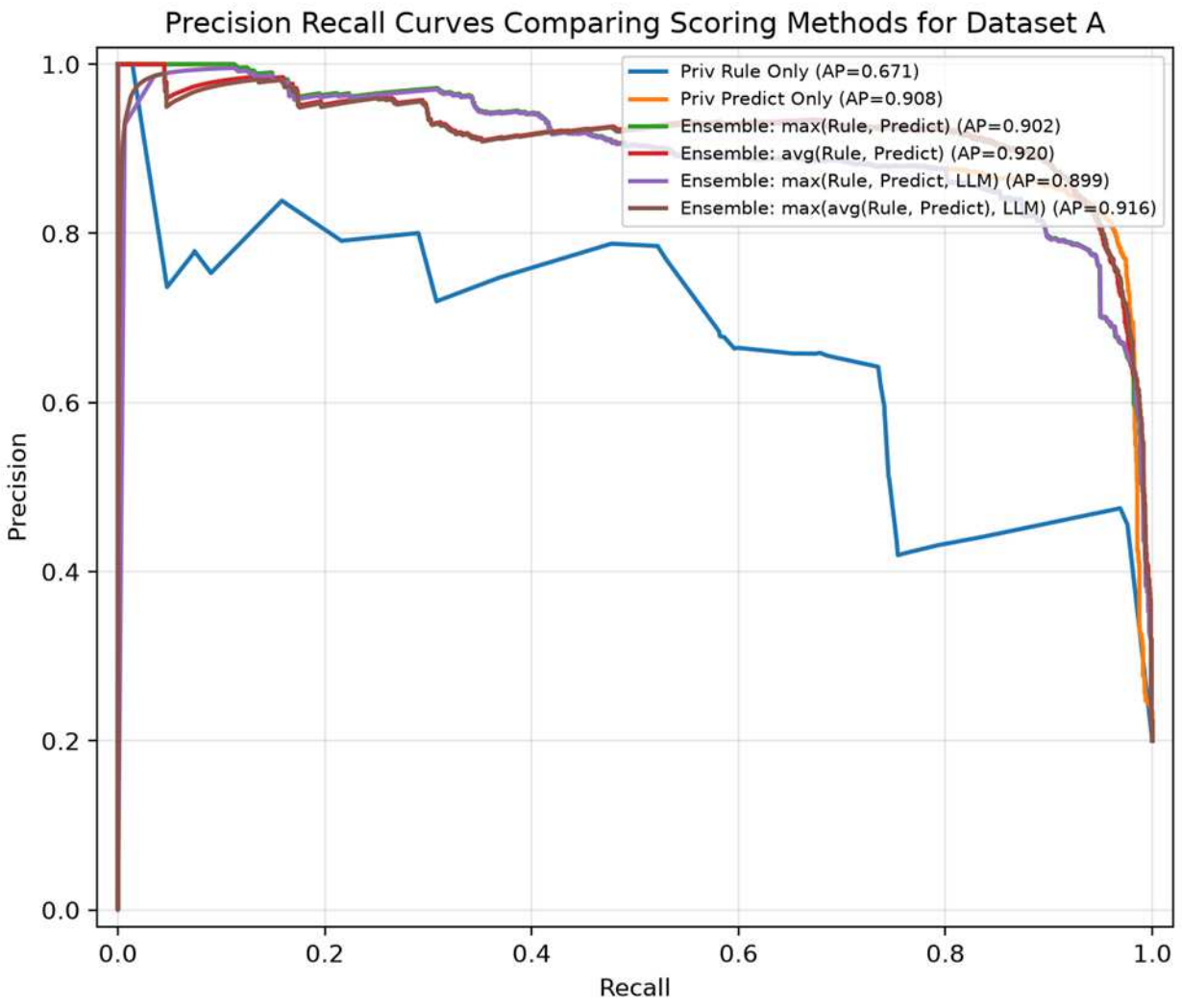

Fig. 12. Precision-recall curves comparing scoring methods for Dataset A.

Fig. 13 shows the same comparison for Dataset B. Priv Predict alone achieves the highest AP (0.388), narrowly ahead of the avg-based ensembles (0.373) and the max-based ensembles (0.346-0.347); Priv Rule alone is again weakest (0.320). As with Dataset A, adding Priv LLM via a simple maximum leaves AP essentially unchanged (0.346 to 0.347 for max; 0.373 to 0.373 for avg-then-max), consistent with 7 of 13 redeemed documents being true positives and 6 false positives (Section IV-C). Across both datasets, averaging Rule and Predict beats taking their maximum, and a simple maximum does not capture Priv LLM's value in a pooled metric: its contribution is concentrated in a small, deliberately selected set of documents and shows up as targeted recall recovery and an auditable rationale rather than a shift in the overall curve.

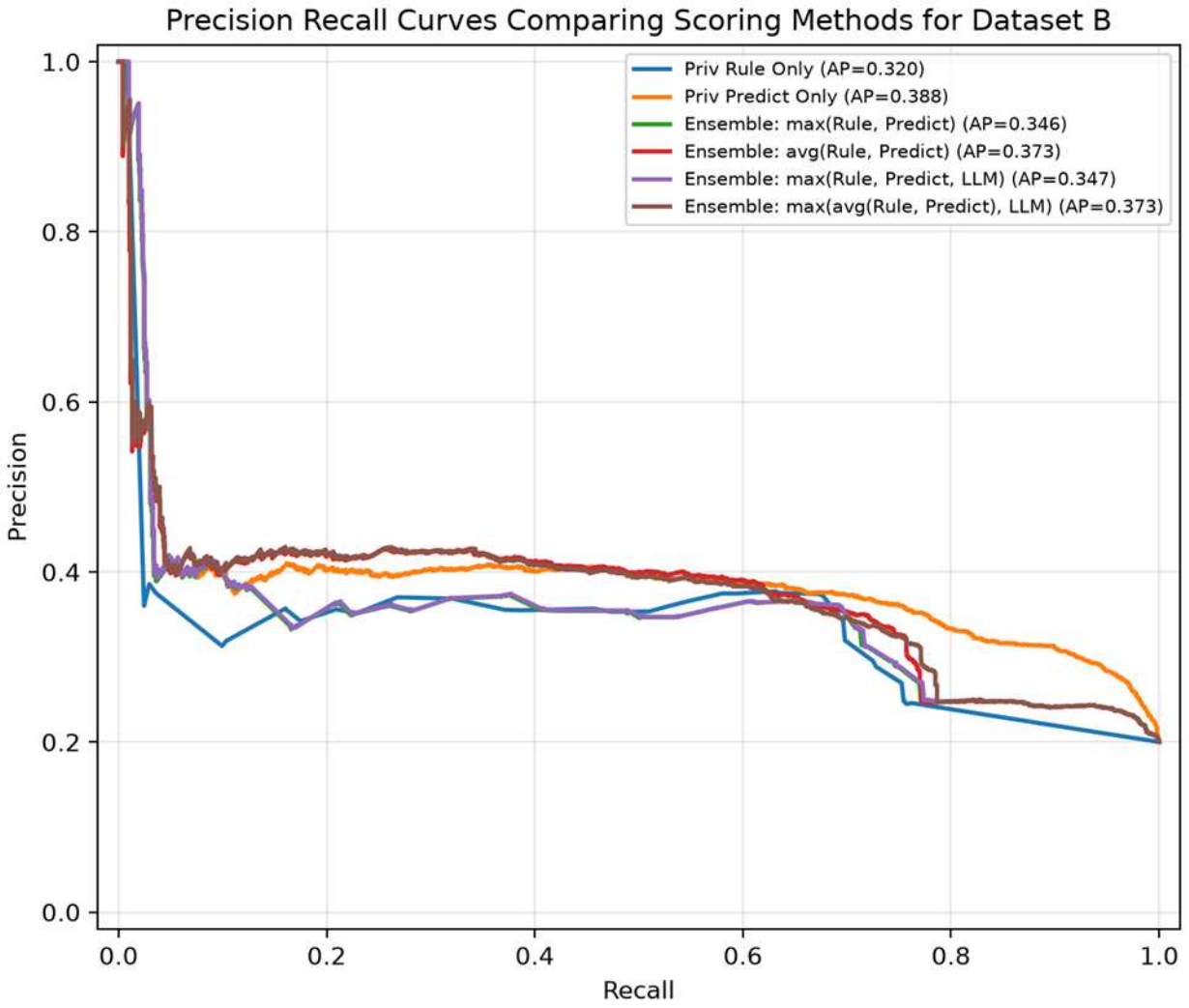

Fig. 13. Precision-recall curves comparing scoring methods for Dataset B.

Fig. 14 and Fig. 15 break the final ensemble score, max(Rule, Predict, LLM), down by bucket for Dataset A and B. The pattern matches Sections IV-A and IV-B: for Dataset A, Outside Counsel and In-House Counsel sustain precision above roughly 0.85 across nearly the full recall range, Priv Terms is consistently weaker (0.7-0.9), and the pooled All Buckets curve tracks within the envelope of the three signal-bearing buckets, pulled down by Priv Terms' larger population share (4,927 of 10,000). For Dataset B, all three signal-bearing buckets are substantially less discriminative than in Dataset A, with In-House Counsel exceeding Outside Counsel for most of the recall range, and Priv Terms again weakest. In both datasets, No Hits produces a near-zero, sawtooth-shaped curve from its extremely low base rate (5 of 1,482 for A; 35 of 723 for B), where each true positive produces a brief, isolated spike rather than a sustained trend.

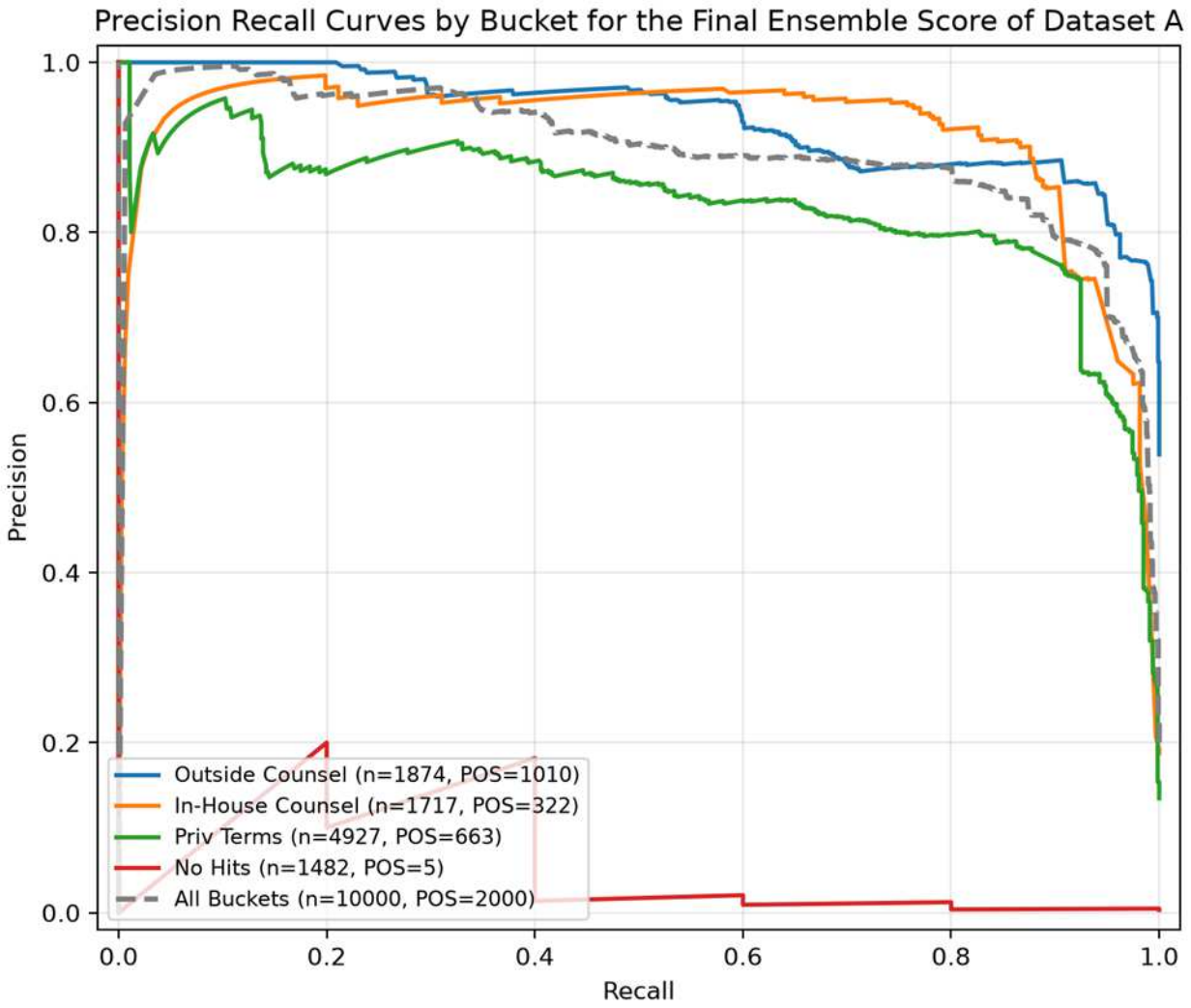

Fig. 14. Precision-recall curves by bucket for the final ensemble score, max(Priv Rule, Priv Predict, Priv LLM) (Dataset A).

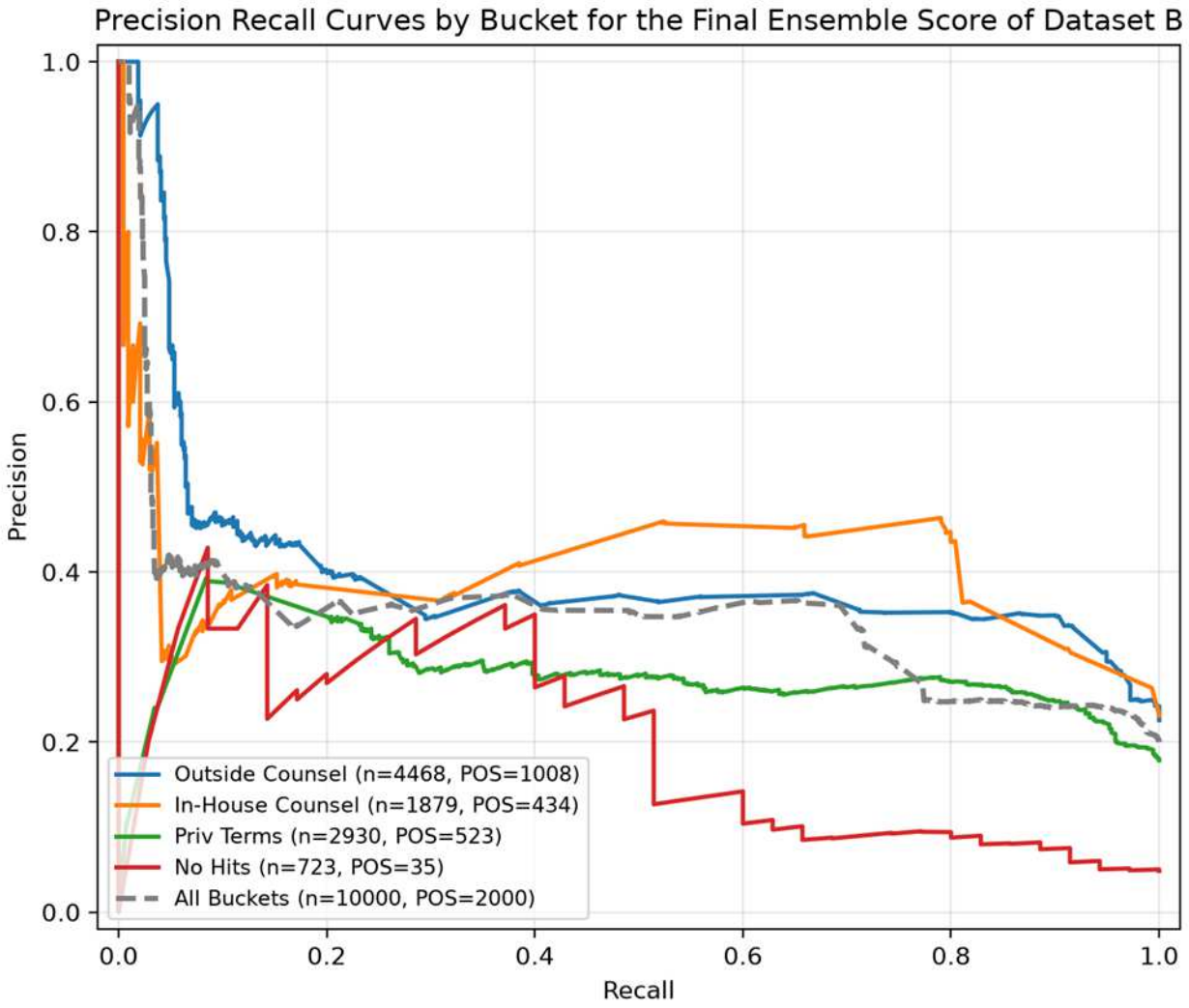

Fig. 15. Precision-recall curves by bucket for the final ensemble score, max(Priv Rule, Priv Predict, Priv LLM) (Dataset B).

Fig. 16 summarizes AP for all six strategies side by side for both datasets. Two patterns stand out. First, every strategy is substantially weaker on Dataset B than Dataset A, reflecting the lower overall precision seen throughout this section and the per-matter tuning of Priv Rule and Priv Predict rather than a single fixed threshold. Second, the gap between Priv Rule alone and every other strategy is far larger than the gaps among Priv Predict alone and the four combined strategies (at most 0.03 AP apart on either dataset); this indicates Priv Predict's learned scoring carries most of the discriminative value, and that Priv Rule, the max/avg combination, and Priv LLM add value mainly through recall recovery, bucket-level targeting, and explainability rather than a large additional lift to pooled AP.

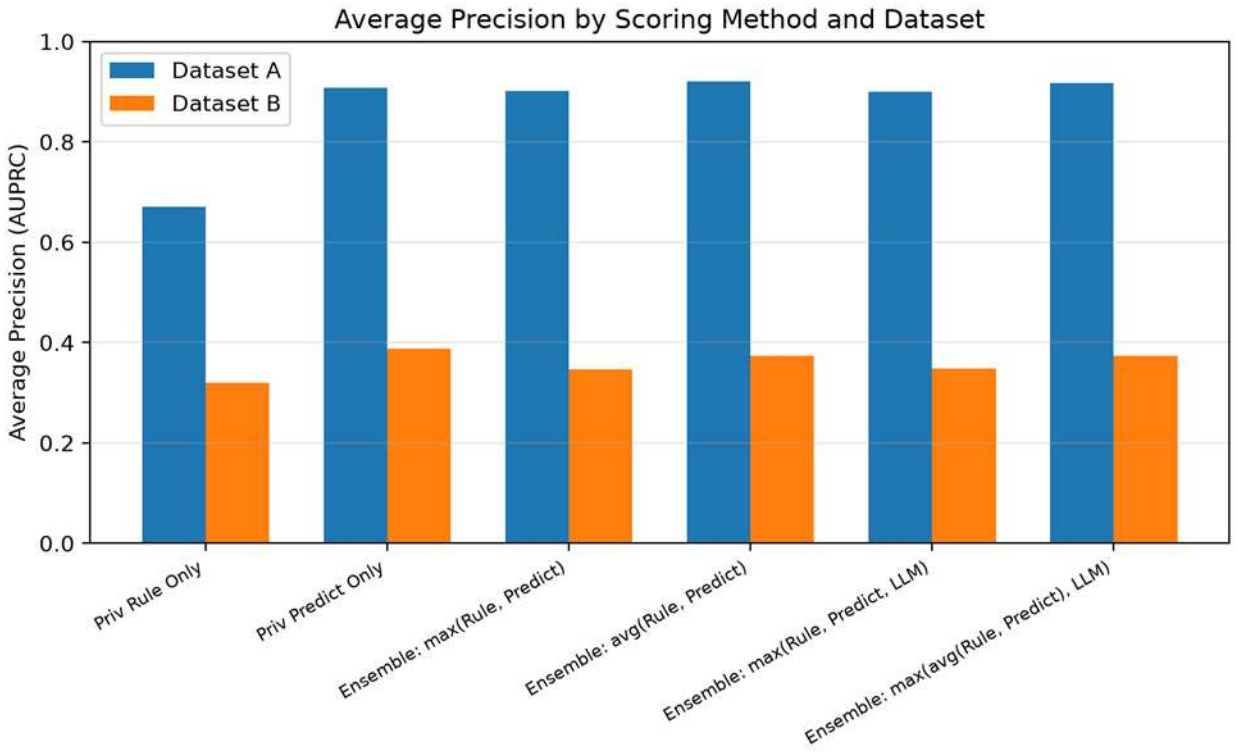

Fig. 16. Average precision by scoring method and dataset.

Taken together, Sections IV-A through IV-D show the three methods are complementary rather than strictly additive in a single pooled metric: Priv Rule gives fast, auditable coverage within the three signal-bearing buckets but is blind outside them; Priv Predict gives the strongest standalone signal across both datasets and all buckets; and Priv LLM, though too narrowly triaged to move pooled AP consistently, recovers real privileged documents the rule-and-ML ensemble would miss and gives every redemption a legible rationale. Performance also varies substantially by matter and bucket, the empirical justification for per-bucket, per-matter tunable thresholds (Sections II, III) rather than a single global cutoff.

# V. Conclusion and Future Work

We have described and empirically evaluated a compound framework for privilege document detection that sequences entity-resolved signature detection, hierarchical term-based bucketing, rule-based scoring with explicit breaker rules, machine learning, and cost-aware, context-enriched LLM adjudication, implemented end-to-end across an integrated application suite. Combining these methods is motivated by several benefits no single method provides alone: each has a different failure mode (rigid rules, ML overfitting, LLMs swayed by superficial cues such as a law-firm domain), so agreement yields high-confidence determinations while disagreement flags a document for targeted scrutiny. Hierarchical bucketing lets Priv Rule and Priv Predict specialize per bucket, and propagating entity mapping, bucket assignment, and triggered rules as grounding context lets Priv LLM reason more reliably than from document text alone; breaker rules add a conservative check against over-designating boilerplate as privileged, and transparent rule and LLM output gives every determination a legible rationale.

Evaluated on two independent, real-world matters (Dataset A and B), the components proved complementary rather than additive: Priv Predict was the strongest standalone discriminator on both, Priv Rule offered fast, zero-training-cost coverage and an auditable breaker-rule safety net, and Priv LLM, though triaged to only a few hundred documents per matter, recovered real privileged documents the rule-and-ML ensemble would have missed and attached a rationale to every redemption. Performance varied substantially by matter and bucket, with Outside/In-House Counsel consistently strongest, Priv Terms consistently weakest, and No Hits behaving as a near-signal-free catch-all; this heterogeneity justifies the framework's per-matter, per-bucket tunable thresholds over a single global cutoff.

Future work includes feeding human and Priv LLM decisions back into Priv Predict's training data and STR's term lists; expanding the breaker rule library from observed false positives across matters; and extending term lists and prompts to additional languages and jurisdictions. Our results point to two further directions. First, because Priv LLM's redemptions split roughly evenly between true and false positives on both matters (Section IV-C), a matter-specific prompt, rather than one generic prompt, could improve redemption precision. Second, because the signal-bearing buckets differ substantially in base rate and discriminative power (Section IV-D), selecting triage score bands per bucket, rather than once across all buckets, could concentrate Priv LLM's cost where it adds the most value. Finally, because a simple maximum does not fully capture Priv LLM's contribution in pooled precision-recall terms, future work should explore calibrated or learned combination rules in its place.

# Acknowledgment

The authors acknowledge the use of Claude (Anthropic) to assist with reviewing, editing, and formatting this manuscript.